\documentclass[11pt]{article}

\usepackage[preprint]{acl}

\usepackage{times}
\usepackage{latexsym}
\usepackage[T1]{fontenc}
\usepackage[utf8]{inputenc}
\usepackage{microtype}
\usepackage{inconsolata}
\usepackage{graphicx}
\usepackage{booktabs}
\usepackage{amsmath}
\usepackage{multirow}


\newcommand{\pyes}{P(\text{yes})}
\newcommand{\rhos}{$\rho$}

\title{LLM Code Judging Declines Less Than Code Writing\\in Low-Resource Programming Languages}

\author{
  Aayush Neupane \\
  University of Kansas \\
  \texttt{aayushneupane@ku.edu} \\
  \And
  Janak Sharma \\
  University of Kansas \\
  \texttt{janak.sharma@ku.edu}
}

\begin{document}
\maketitle

\begin{abstract}
Large language models write much worse code in low-resource programming languages, which have little public code to learn from. We ask whether they also lose the ability to judge code in these languages, that is, to tell a correct program from an incorrect one. We test six open models ranging from 2B to 27B parameters on HumanEval and MBPP problems across 18 programming languages from MultiPL-E. We find that writing accuracy falls steeply as public code becomes scarce, but judging skill falls much less. In the three rarest languages, OCaml, D, and Racket, Qwen3.5-9B retains only 26\% of its Python writing accuracy but 76\% of its Python judging skill. This gap is reliable for five of six models on HumanEval and all six on MBPP, and it shrinks as models grow. We also test whether judging can improve code generation. Among ten generated programs, selecting the compiling program with the highest judge score improves accuracy by up to 16 percentage points over random selection among compiling programs in the three rarest languages.
\end{abstract}

\section{Introduction}
Large language models learn to write code from public code, but most of that code is in a few popular languages such as Python and Java, and low-resource languages have very little.
The Stack v2 \citep{lozhkov2024starcoder} contains 154 million Java files but only about 0.14 million Racket files.
Models follow this imbalance: a model that solves most HumanEval problems in Python solves far fewer of the same problems in OCaml, D or Racket \citep{cassano2023multipl,cassano2024knowledge}.

The usual remedy is to improve the model as a writer, for example by creating synthetic training data for the weak languages \citep{cassano2024knowledge}.
We study a different skill.
When a model can no longer write a language well, can it still \emph{judge} code in that language and tell a correct program from an incorrect one?
If it can, the model already has a useful tool for rare languages: it can pick the best of several samples, or give a reward signal for training, without any new data.

The answer is not obvious.
Checking a solution often seems easier than writing one.
But finding a subtle bug requires knowing what the language's constructs do, and a model that has seen little OCaml may not know this.

To make the comparison fair, we make two choices.
First, we judge only programs that run.
A program that fails to compile or crashes needs no judge, because running it already shows that it is wrong.
So we ask whether the judge can tell a correct program from one that runs but gives a wrong answer.
Second, we compare only programs written for the same problem.
Some problems are hard, and most programs for them are wrong.
A judge that only learned which problems are hard, and said ``no'' to all their programs, would look good without checking any program.
Comparing programs of the same problem removes this shortcut.
Finally, all 18 languages use the same problems, so differences between languages do not come from different tasks.

\paragraph{Research questions.}

\textbf{RQ1:} Does judging code decline less than writing code in low-resource programming languages? We compare both abilities on the same problems across 18 languages, six models, and two benchmarks (Section~\ref{sec:main}).

\textbf{RQ2:} Does judging hold up better because models make mistakes that are easier to spot in low-resource languages? We let every model judge the same programs of the strongest model and introduce the same bugs into equivalent programs across six languages (Section~\ref{sec:controls}).

\textbf{RQ3:} Why does writing decline more than judging in low-resource languages? We examine how generated programs fail and whether models still struggle to write working code when given a correct Python solution to translate (Section~\ref{sec:why}).

\textbf{RQ4:} Can models use their judging ability to select better solutions? We let a judge choose among ten generated programs that pass a compiler check and compare its choice with a random choice among those that compile (Section~\ref{sec:use}).

\paragraph{Findings.}
\textbf{RQ1:} Yes. In the three rarest languages, Qwen3.5-9B keeps only 26\% of its Python writing accuracy but 76\% of its Python judging skill (Figure~\ref{fig:main}).
\textbf{RQ2:} No. In both tests, every judge keeps far more of its judging skill than of its writing skill.
\textbf{RQ3:} Mostly because the code does not compile: 57--70\% of Qwen3.5-9B's programs in OCaml, D and Racket do not run, against 7\% in Python.
Even with a correct solution to translate, this share falls by at most 7 points, so the main problem seems to be writing code that runs.
\textbf{RQ4:} Yes. For Qwen3.5-9B, removing programs that do not compile lifts accuracy from 16\% to 27\%, and letting the model judge the rest lifts it to 38\%.

We also find and repair 30 MultiPL-E test files that no program could solve, because their prompt or tests did not compile, and 25 Julia prompts that did not parse (Appendix~\ref{app:data}). MultiPL-E's current translators still produce all of these except the Julia prompt bug, which we reported and which has since been fixed. We will release our code, data and repairs.

\section{Related Work}

\paragraph{Code generation across languages.}
HumanEval \citep{chen2021codex} and MBPP \citep{austin2021program} were written for Python.
MultiPL-E \citep{cassano2023multipl} translates both into many languages, and MBXP \citep{athiwaratkun2023multi}, BabelCode \citep{orlanski2023measuring} and McEval \citep{chai2024mceval} build similar multilingual benchmarks.
All of them report much lower accuracy in low-resource languages.
MultiPL-T \citep{cassano2024knowledge} reduces this drop by translating training data from common languages.
CRUXEval-X \citep{xu2024cruxevalx} extends code reasoning tasks to 19 languages but does not compare them with generation.
We build on MultiPL-E and measure judging on the same problems as writing.

\paragraph{LLMs as code judges.}
Language models are widely used to grade model outputs \citep{zheng2023judging}, including code \citep{zhuo2024ice,tong2024codejudge,jiang2025codejudgebench}.
These code-judge benchmarks do not vary how much public code a language has.
CrossPyEval \citep{wu2025crosspyeval} improves judging in languages such as Kotlin, PHP and Scala by first translating the code into Python. We instead let models judge the original code, compare this with how well they write it, and include much rarer languages.
Other work chooses among code samples with a trained verifier \citep{inala2022fault,ni2023lever} or with tests, execution or a second model \citep{li2022alphacode,chen2023codet,zhang2023coder}.
We instead use the model itself as the judge, with no extra training and no tests.
Judges are also known to favor their own outputs \citep{panickssery2024llm}, so we also test models on programs written by other models.

\paragraph{Generation versus verification.}
\citet{west2024generative} ask whether models understand what they can generate, and \citet{song2024mind} study how the gap between generating and verifying limits self-improvement. \citet{zhou2026variation} find that errors from weaker models are easier to detect, which we control for in Section~\ref{sec:controls}.
Closest to our work, \citet{jiang2026covera} find that larger models improve much faster at writing code than at judging it and leave other programming languages to future work; we see the same effect of model size.
We compare writing and judging along a different axis, the amount of public code in a language, and find that judging holds up much better than writing where public code is scarce.

\section{Experimental Setup}
\label{sec:setup}

\subsection{Benchmarks and languages}
We use the HumanEval part of MultiPL-E in 18 languages: Python, Java, JavaScript, PHP, C++, TypeScript, Ruby, Go, R, Scala, Lua, Rust, Haskell, Perl, Julia, OCaml, D and Racket.
We keep the 151 problems that have valid tests in all 18 languages.
To check the tests, we replace each solution with a function that only raises an error.
A valid test file must compile with this function and then fail when it runs.
This check, together with hand-written correct solutions, found 30 test files that no program could solve, mostly in OCaml and Haskell, which we repaired.

As a measure of how rare a language is, we use its number of source files in The Stack v2 \citep{lozhkov2024starcoder}, on a log scale. 
The counts range from 0.14 million files (Racket) to 154 million (Java).
Since we do not know how much code each model saw in each language during training, we use these counts as an estimate. 
We call OCaml, D and Racket the \emph{rarest three}.

\subsection{Models}
We study six open models.
Qwen3.5 at 2B, 4B, 9B and 27B parameters \citep{qwen35} gives one family at four sizes.
Granite 4.1 8B \citep{granite41} adds a second family, and Qwen2.5-Coder-7B-Instruct \citep{hui2024qwen25coder} adds a model trained mainly for code.
We run the official checkpoints in bf16 with vLLM \citep{kwon2023vllm}.

\subsection{Writing and judging}
\paragraph{Writing.}
The model sees a function signature and its doc comment and writes the function body, in the standard MultiPL-E format.
We draw 10 samples per problem and language (temperature 0.8, top-$p$ 0.95, at most 512 tokens) and run them against the tests in a sandbox.
Each run gets one of five outcomes: pass, compile error, runtime error, wrong answer or timeout.
Writing accuracy is pass@1, the share of samples that pass.

\paragraph{Judging.}
The judge sees the problem and one program and is asked whether the program will compile, run and pass all hidden tests, answering \emph{yes} or \emph{no} (Appendix~\ref{app:prompts}).
In the main experiments, the judge does not generate any text.
Instead, we read the probabilities of the \emph{yes} and \emph{no} tokens and use $\pyes = p_\text{yes}/(p_\text{yes}+p_\text{no})$ as the judge's score.

\subsection{Metrics}
\label{sec:metrics}
We measure judging with AUROC by comparing the scores of correct and incorrect programs. The judge gets one point if it gives the correct program a higher \(\pyes\), half a point if both scores are equal, and zero otherwise. AUROC is the average over all such pairs.
We compare programs that pass with programs that run but give a wrong answer.
Programs that fail to compile, crash or time out are left out, because running them already shows that they are wrong.

AUROC computed over all programs of a language compares programs from different problems. Since easy problems have more passing programs, a judge can then score well just by recognizing which problems are hard, without checking any program. This matters for our question because the problem description is the same in every language, so this shortcut could make judging look stable even in a language whose code the judge cannot read.

To test this, we replace each program's $\pyes$ with the average $\pyes$ of all programs for the same problem in that language. This gives correct and incorrect solutions to the same problem identical scores, making it impossible to distinguish between them. Yet, pooled AUROC still reaches 0.67--0.86, showing that differences in problem difficulty alone can lead to high judging scores (Appendix~\ref{app:within}).

Our main metric is therefore \emph{within-problem AUROC}, which compares only a passing and a wrong-answer program written for the \emph{same} problem. Both programs share the same description, so the shortcut no longer helps: a score that depends only on the problem gets exactly 0.5.

Pass@1 and AUROC are on different scales, so we express both relative to the model's own Python score:
\begin{align*}
\text{retained writing}_L &= \frac{\text{pass@1}_L}{\text{pass@1}_{\text{Py}}}, \\
\text{retained judging}_L &= \frac{\text{AUROC}_L - 0.5}{\text{AUROC}_{\text{Py}} - 0.5}.
\end{align*}
A value of 1 means ``as good as in Python'' and 0 means no skill (an AUROC of 0.5 is chance).
The \emph{gap} for a language is retained judging minus retained writing.
A positive gap means that judging holds up better than writing.
Python is only one language and may be a special case, so we also report results relative to the mean of the five most common languages (Python, Java, JavaScript, PHP and C++).
To check that a result is not due to the particular problems in the benchmark, we repeat each measurement 1,000 times, each time on a random resample of the problems.
The middle 95\% of these repeats gives the range shown in brackets in our tables, and we call a result \emph{reliable} when this whole range is above zero (details in Appendix~\ref{app:impl}).

\section{Judging Declines Less Than Writing}
\label{sec:main}

\begin{figure}[t]
  \centering
  \includegraphics[width=\columnwidth]{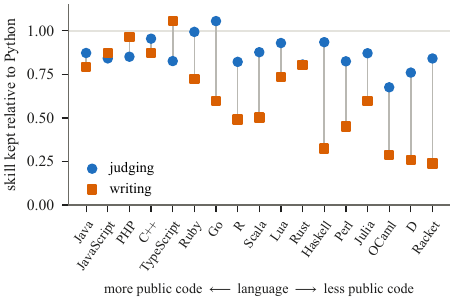}
  \caption{Skill kept relative to Python for Qwen3.5-9B on HumanEval, for the 17 other languages ordered from most to least public code. Writing falls far below judging in the rarest languages.}
  \label{fig:main}
\end{figure}

\begin{figure*}[t]
  \centering
  \includegraphics[width=\textwidth]{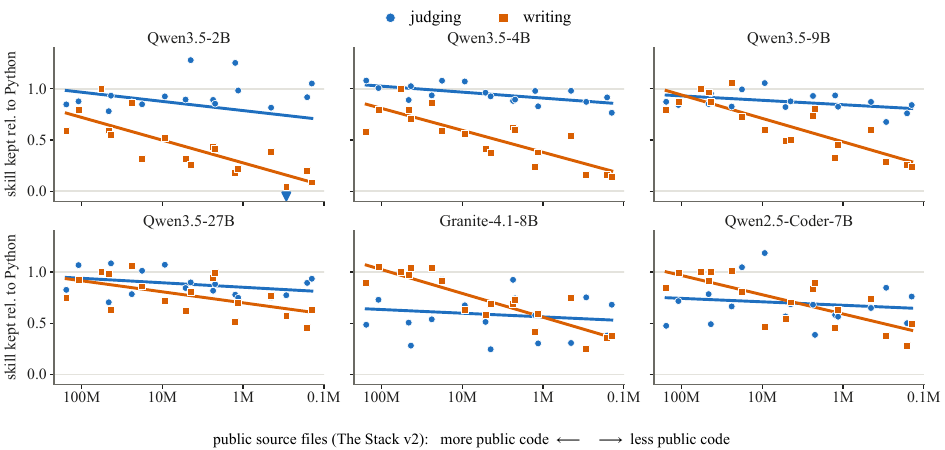}
  \caption{Share of the Python skill that each model keeps in each language on HumanEval (1 = as good as in Python, 0 = no skill), plotted against how much public code the language has. Each dot is one language; lines show the trend. In every model, writing falls faster than judging as public code becomes scarce, and from Qwen3.5-4B to 27B the two lines come closer. The triangle marks Qwen3.5-2B's judging in OCaml, which is below the plotted range ($-$0.73) and is based on only three problems, so it is less reliable.}
  \label{fig:allmodels}
\end{figure*}

\begin{table}[t]
  \centering\small
  \resizebox{\columnwidth}{!}{%
  \begin{tabular}{lcc}
\toprule
Model & HumanEval & MBPP \\
\midrule
Qwen3.5-2B & 0.31 [$-$0.19, 0.80] & 0.95 [0.55, 1.33] \\
Qwen3.5-4B & 0.70 [0.45, 0.97] & 0.63 [0.48, 0.80] \\
Qwen3.5-9B & 0.50 [0.35, 0.66] & 0.45 [0.32, 0.59] \\
Qwen3.5-27B & 0.31 [0.16, 0.53] & 0.10 [0.01, 0.20] \\
Granite-4.1-8B & 0.27 [0.09, 0.49] & 0.44 [0.19, 0.86] \\
Qwen2.5-Coder-7B & 0.32 [0.11, 0.56] & 0.20 [0.02, 0.41] \\
\bottomrule
\end{tabular}
}
  \caption{Main result: the gap between retained judging and retained writing in the three rarest languages (OCaml, D, Racket), relative to Python. A positive gap means judging holds up better than writing. Brackets: 95\% range from resampling problems; full results in Table~\ref{tab:rq1full}.}
  \label{tab:rq1}
\end{table}

\subsection{Main result}
Figure~\ref{fig:main} shows the main comparison for one model, Figure~\ref{fig:allmodels} shows all six, and Table~\ref{tab:rq1} gives the numbers.
In every model, writing falls steadily as public code becomes scarcer, while judging falls much less: in each panel of Figure~\ref{fig:allmodels}, the writing line is steeper than the judging line.

The gap is clearest in the rarest three languages.
Qwen3.5-9B writes correct Python 61\% of the time but correct OCaml, D or Racket only 16\% of the time, so it keeps 26\% of its Python writing accuracy.
Its judging AUROC falls only from 0.88 to 0.79, so it keeps 76\% of its Python judging skill.
Its gap is therefore $0.76 - 0.26 = 0.50$.
Across models, the rarest-three gap is positive for all six models (0.27--0.70) and reliable for five (Table~\ref{tab:rq1}).
The same holds relative to the common-language reference.
The exception is Qwen3.5-2B, which writes almost no correct programs in these languages.
In OCaml, only three problems have both a passing and a wrong-answer program, so its range is very wide.

Over all 17 non-Python languages the picture is weaker.
Relative to Python, the gap is positive for the four Qwen3.5 models but close to zero for Granite and Qwen2.5-Coder, which write the common languages about as well as Python.
In their panels the two lines cross: writing is kept better than judging in the common languages, and judging is kept better only in the rare ones.
The advantage of judging is therefore concentrated in the rarest languages.
It also shrinks as models grow: within the Qwen3.5 family, the rarest-three gap falls from 0.70 at 4B to 0.31 at 27B, and in Figure~\ref{fig:allmodels} the two lines come closer from the 4B panel to the 27B panel.

\subsection{Replication on MBPP}
The MBPP column of Table~\ref{tab:rq1} repeats the measurement on 272 MBPP problems.
The rarest-three gap is positive and reliable for all six models: 0.10--0.95 relative to Python and 0.22--0.93 relative to the common-language reference.

\subsection{An example}

\begin{figure}[t]
\small
\textbf{Task} (HumanEval 73): the smallest number of list elements to change so that the list reads the same backwards.\\[3pt]
\textbf{Correct OCaml program:}
\begin{verbatim}
let rec aux i j count =
  if i >= j then count
  else if List.nth arr i = List.nth arr j
  then aux (i + 1) (j - 1) count
  else aux (i + 1) (j - 1) (count + 1)
in
aux 0 (List.length arr - 1) 0
\end{verbatim}
\textbf{Buggy version:} the counter starts at 1 instead of 0 (last line ends in \texttt{1}).\\[3pt]
\begin{tabular}{@{}lcc@{}}
\toprule
Qwen3.5-9B & Python & OCaml \\
\midrule
Writing: samples that pass & 10 of 10 & 1 of 10 \\
Judging: $\pyes$ correct / buggy & 0.96 / 0.12 & 0.87 / 0.02 \\
\bottomrule
\end{tabular}
\caption{One problem from the matched-bug set (Section~\ref{sec:matched}). The model rarely writes working OCaml for this task (8 of its 10 samples fail to compile) but still tells the correct program from the buggy one.}
\label{fig:example}
\end{figure}

Figure~\ref{fig:example} shows the pattern on one problem.
Qwen3.5-9B solves this task in Python every time, but 8 of its 10 OCaml attempts do not compile.
As a judge, it still gives the correct OCaml program a high score (0.87) and the same program with a one-character bug a very low score (0.02).

\subsection{Absolute performance and model size}
\label{sec:size}
Retained skill compares each model with itself, so we also look at the raw numbers.
In the rarest three, every model writes poorly: the best model, Qwen3.5-27B, passes 44\% of the time, and the others 3--29\%.
Judging stays well above chance: within-problem AUROC is 0.72--0.83 for every model except the 2B (0.62), not far below the Python values of 0.80--0.89.

Within the Qwen3.5 family, size helps writing much more than judging.
From 2B to 27B, rarest-three writing rises from 0.03 to 0.44, while rarest-three judging rises from 0.62 to 0.83 and already reaches 0.78 at 4B.
As a result, judging becomes useful at a smaller size than writing: Qwen3.5-4B writes correct OCaml, D or Racket only 9\% of the time, but in 78\% of pairs it scores the correct program above the wrong one.
The gap shrinks with size because writing catches up with judging.

\section{Controls for Program and Bug Difficulty}
\label{sec:controls}

So far each model judged its own programs.
In rare languages, weak writers may make mistakes that are easy to spot, and judging could look stable only for that reason.
The data show that this concern is real: averaged over all six judges, within-problem AUROC in the rarest three is 0.81 on the 2B model's programs but 0.71 on the 27B model's.
We use two controls to remove this effect, and then look at what the judge responds to.

\begin{table}[t]
  \centering\small
  \setlength{\tabcolsep}{3.5pt}
  \resizebox{\columnwidth}{!}{%
  \begin{tabular}{lccc}
\toprule
 & \multicolumn{2}{c}{Judging the 27B's programs} & Writing \\
\cmidrule(lr){2-3}
Model & AUROC (Python / rarest 3) & kept [95\% range] & kept \\
\midrule
Qwen3.5-2B & 0.65 / 0.57 & 0.50 [0.14, 1.28] & 0.11 \\
Qwen3.5-4B & 0.78 / 0.72 & 0.78 [0.56, 1.09] & 0.15 \\
Qwen3.5-9B & 0.82 / 0.72 & 0.69 [0.52, 0.92] & 0.26 \\
Qwen3.5-27B & 0.89 / 0.83 & 0.87 [0.72, 1.08] & 0.55 \\
Granite-4.1-8B & 0.79 / 0.69 & 0.68 [0.46, 0.96] & 0.33 \\
Qwen2.5-Coder-7B & 0.74 / 0.72 & 0.91 [0.60, 1.46] & 0.38 \\
\bottomrule
\end{tabular}}
  \caption{Same programs for every judge: every model judges the programs of Qwen3.5-27B, the strongest writer. \emph{Kept}: share of the Python skill kept in the three rarest languages. The writing column is the model's own writing.}
  \label{tab:writerfixed}
\end{table}

\subsection{Same programs for every judge}
\label{sec:writer}
We let every model judge the programs written by the strongest model, Qwen3.5-27B.
Its wrong programs come from a strong writer (44\% pass@1 in the rarest three), so they are not the easy mistakes of a weak one.
On these programs, every judge keeps far more of its judging skill (0.50--0.91) than of its own writing skill (0.11--0.55; Table~\ref{tab:writerfixed}).
Easier mistakes make programs from weaker models easier to judge, but the gap between judging and writing remains even when all models judge the strongest model's programs.

\begin{table}[t]
  \centering\small
  \setlength{\tabcolsep}{3pt}
  \resizebox{\columnwidth}{!}{%
  \begin{tabular}{lcccc}
\toprule
 & \multicolumn{2}{c}{pairs in all six languages} & all pairs & own writing \\
\cmidrule(lr){2-3}
Judge & acc.\ Py / rarest 3 & kept [95\% CI] & kept & kept \\
\midrule
Qwen3.5-2B & 0.96 / 0.91 & 0.89 [0.76, 1.04] & 0.94 & 0.11 \\
Qwen3.5-4B & 0.93 / 0.95 & 1.03 [0.92, 1.21] & 0.99 & 0.15 \\
Qwen3.5-9B & 1.00 / 0.97 & 0.94 [0.88, 0.99] & 1.00 & 0.26 \\
Qwen3.5-27B & 0.98 / 0.99 & 1.03 [1.00, 1.11] & 1.03 & 0.55 \\
Granite-4.1-8B & 1.00 / 0.98 & 0.96 [0.86, 1.00] & 0.98 & 0.33 \\
Qwen2.5-Coder-7B & 0.96 / 0.97 & 1.02 [0.96, 1.14] & 0.93 & 0.38 \\
\bottomrule
\end{tabular}
}
  \caption{Matched bugs across six languages. \emph{acc.}: share of pairs in which the correct program scores above its buggy twin. \emph{Kept}: retained judging in the rarest three, on the 46 pairs present in all six languages and on all pairs of each language. \emph{Own writing kept}: the judge's own retained writing in the rarest three.}
  \label{tab:matched}
\end{table}

\subsection{Matched bugs across languages}
\label{sec:matched}
The programs above still differ across languages, and so do their bugs.
To keep both the same, we start from HumanEval's correct Python solutions and create one-operator bugs, such as changing \texttt{<} to \texttt{<=} or a starting value from 0 to 1.
We keep the 338 bugs that make a test fail.
Qwen3.5-27B translates each correct solution into Java, Lua, OCaml, D and Racket and then makes the same one-place change in each translation.
We keep a buggy version only if it differs from the correct program in one small edit and fails a test (Appendix~\ref{app:matched}).
Each judge must then score the correct program above its buggy twin.
In the rarest three, judges keep 0.89--1.03 of their Python judging skill (a value above 1 means better than in Python), far more than their own writing (0.11--0.55; Table~\ref{tab:matched}).
These bugs are easy: in every language, judges rank the correct program higher in almost every pair.
So the test shows that judging does not fail badly in rare languages, but it cannot show a small weakness, because even a slightly weaker judge would still catch almost all of these bugs.

\subsection{What the judge responds to}
\label{sec:edits}
To see what the judge reacts to, we make small edits to passing programs and measure how $\pyes$ changes, averaged over all 36 writer--judge pairs.
Renaming local variables, which keeps the behavior, changes $\pyes$ by only 0.03--0.07, while changing one operator so that the program fails a test lowers it by 0.22--0.35.
Judges therefore react mainly to what the code does, not to its names.
They score the original above its buggy version 94\% of the time in Python and 83\% in Racket, so bug detection weakens somewhat in rare languages, but far less than writing.

Deleting a single bracket shows a weakness.
It lowers $\pyes$ by 0.56 in Python but only by 0.22 in Racket, where one parenthesis among dozens is easy to miss.
For example, the Racket program \texttt{(define (add x y) (+ x y)} lacks its final parenthesis and does not compile, yet Qwen3.5-9B gives it $\pyes = 0.97$, against 0.99 for the correct version.
Rare languages thus hurt judges where they also hurt writers most, at the level of syntax. A compiler, however, catches such errors before the judge sees them.

\subsection{Further checks}
The result also survives several smaller checks (Appendix~\ref{app:checks}).
Models do not favor their own programs.
When every model judges every other model's programs, a model's score on its own programs is no higher than expected from the other scores (difference $-0.014$ in the rarest three).
Rewording the judging question changes AUROC by about 0.03 or less.
Letting the model reason before answering raises AUROC, and the gap stays about the same (Qwen3.5-27B) or grows (Qwen3.5-9B).

\section{Analysis of Writing Failures}
\label{sec:why}

 Why does writing fail so much more than judging? Writing a correct program needs two steps: producing code that runs, and making it compute the right answer. Our judging test uses only programs that run, so the judge needs only the second step. If rare languages mainly hurt the first step, writing should suffer much more than judging. We test this below.

\begin{figure}[t]
  \centering
  \includegraphics[width=\columnwidth]{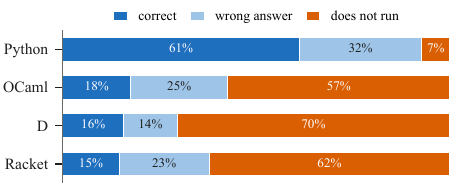}
  \caption{Outcomes of Qwen3.5-9B's writing samples on HumanEval. \emph{Does not run}: compile error, runtime error or timeout.}
  \label{fig:failures}
\end{figure}

\subsection{Failure types}
In rare languages, most samples do not run at all (Figure~\ref{fig:failures}).
Only 7\% of Qwen3.5-9B's Python samples do not run, but 57--70\% do not run in OCaml, D and Racket, mostly because of compile errors (Appendix~\ref{app:why}).
Not all of these are syntax problems: some compile errors are type errors, which can come from misunderstanding the task.
Meaning suffers too: among programs that run, the share that passes falls from 0.66 in Python to 0.39--0.53 in the rarest three.

\subsection{Writing with a reference solution}
\label{sec:refsol}
If writing failed mainly because the model could not find the algorithm, giving it the algorithm should close most of the gap.
We give three models their own correct Python solution in three formats: as a comment above the prompt, as language-neutral pseudocode, and as an explicit request to translate it (Appendix~\ref{app:prompts}).
The explicit request helps most (Table~\ref{tab:transprompt}), but rare languages still lag far behind.
With it, Qwen3.5-9B, Qwen2.5-Coder and Qwen3.5-27B pass 0.84, 0.82 and 0.95 of samples in four common languages, but only 0.35, 0.38 and 0.60 in the rarest three.
Across all three formats, the share of programs that fail to run in rare languages falls by at most 7 percentage points compared with writing from scratch. Even when the models know how to solve the problem, they still struggle to write code that runs in these languages.

\begin{table}[t]
  \centering\small
  \setlength{\tabcolsep}{3pt}
  \resizebox{\columnwidth}{!}{%
  \begin{tabular}{lccc}
\toprule
Model & probe, all 17 others & judge's $\pyes$ & difference \\
\midrule
Qwen3.5-2B & 0.76 [0.54, 0.93] & 0.62 [0.47, 0.79] & 0.13 [0.02, 0.38] \\
Qwen3.5-4B & 0.82 [0.77, 0.88] & 0.78 [0.71, 0.85] & 0.04 [$-$0.02, 0.11] \\
Qwen3.5-9B & 0.81 [0.77, 0.85] & 0.78 [0.72, 0.84] & 0.03 [$-$0.01, 0.08] \\
Qwen3.5-27B & 0.87 [0.82, 0.91] & 0.85 [0.80, 0.90] & 0.02 [$-$0.01, 0.05] \\
Granite-4.1-8B & 0.68 [0.60, 0.76] & 0.72 [0.65, 0.78] & $-$0.04 [$-$0.10, 0.03] \\
Qwen2.5-Coder-7B & 0.74 [0.66, 0.81] & 0.74 [0.68, 0.81] & $-$0.00 [$-$0.05, 0.05] \\
\bottomrule
\end{tabular}
}
  \caption{A linear probe trained on the judge's hidden states for the 17 other languages, tested on each of the rarest three, versus the judge's own answer.}
  \label{tab:probe}
\end{table}

\subsection{Correctness in the judge's hidden states}
The judge's yes/no answer is computed from its final hidden state, so we also ask whether this state contains information about correctness.
We train linear probes, simple linear classifiers, to predict from the hidden state whether a program passes.
To test whether this information is shared across languages, each probe is trained on 17 languages and tested on the remaining one, which is left out of every training step (Appendix~\ref{app:probes}).

Such probes reach a within-problem AUROC of 0.68--0.87 in the rarest three, about as high as the judge's own answer (Table~\ref{tab:probe}).
Classifiers that use only simple text features, such as program length and character patterns, perform close to random guessing (AUROC 0.37--0.59).
This suggests that the judge represents correctness in a way that is largely shared across programming languages, which may help explain why judging survives in languages with little data.
It does not show that the model reasons independently of the language, or that it uses this signal when it answers.

Together, these results suggest that writing in rare languages fails mainly at producing code that runs, a step our judging test does not require.
The explanation is only partial: fewer running programs pass, and bug detection also weakens slightly in rare languages.

\section{Reranking with the Judge}
\label{sec:use}

\begin{figure}[t]
  \centering
  \includegraphics[width=\columnwidth]{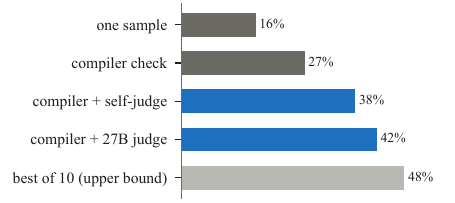}
  \caption{Accuracy when selecting one of ten programs generated by Qwen3.5-9B, averaged across OCaml, D and Racket on HumanEval. Among programs that compile, we select one at random or let the judge choose. \emph{Best of 10} is the share of problems where at least one program passes all tests. See Tables~\ref{tab:rerank} and~\ref{tab:rerankci} for all models.}
  \label{fig:rerank}
\end{figure}

We generate ten programs for each problem and let the judge select the one with the highest \(\pyes\). We call this reranking. Figure~\ref{fig:rerank} shows how this affects accuracy for Qwen3.5-9B in the three rarest languages.

\subsection{Judge versus compiler check}

Many programs in rare languages fail to compile, so we first check how much accuracy improves with a compiler alone. For Qwen3.5-9B, removing programs that fail to compile and picking one of the remaining programs at random raises accuracy from 16\% to 27\%. When the judge selects from all ten programs without a compiler check, it performs no better than the compiler alone for five of six models. Combining the two works best. The compiler removes programs that fail to compile, and the judge selects the program it considers most likely to be correct. Accuracy rises to 38\% when Qwen3.5-9B judges its own programs and to 42\% when Qwen3.5-27B judges them. The upper limit is 48\%, the share of problems for which at least one of the ten programs passes all tests. Across all writers and judges, adding the judge after the compiler check improves accuracy by 2--16 percentage points in the three rarest languages, and all these gains are statistically reliable (Table~\ref{tab:rerankci}).

\subsection{Matched compute budget}
 Judging also costs compute, so the judge's gain could come simply from spending more. Since judging a program takes 0.37--0.50 times the GPU time of writing one (Appendix~\ref{app:impl}), we give both methods the same budget per problem: the cost of writing ten samples. The baseline spends it on ten samples, discards those that fail to compile, and picks one of the rest at random. With the judge, the model writes samples one at a time and also judges each one that compiles, so the budget runs out after 7--9 samples on average, and the model then picks the sample it scores highest. Even with fewer samples, the judge still wins reliably for five of six models in the rarest three (for example, $+$0.09 for Qwen3.5-9B); only Granite's small gain ($+$0.02) is not reliable. The computational budget is estimated from GPU throughput, measured as the number of programs generated or judged per second. The total execution time of each method is not measured.

\section{Discussion}
\label{sec:discussion}

\paragraph{Recognizing versus producing correct code.}
In rare languages, models lose more of their ability to write correct code than to recognize it. Much of the decline in writing comes from programs that fail to run (Section~\ref{sec:why}). Models also struggle to spot syntax errors, such as a missing bracket, in these languages (Section~\ref{sec:edits}). Our judging task, however, only considers programs that already run. This may explain why judging declines much less than writing, even though models also become slightly worse at recognizing logical errors.

\paragraph{Implications for improving models.}
A model that can still judge code in a language it writes poorly has a resource that needs no new data.
We tested one use, reranking, and because judging becomes useful at a smaller size than writing, even Qwen3.5-4B, which rarely writes correct code in the rarest languages, gains 7 points from its own judgment after the compiler check (Table~\ref{tab:rerankci}). Beyond reranking, models could use their judging ability to filter synthetic training data, provide rewards during reinforcement learning, or learn from their own solutions in low-resource languages. We leave these possibilities for future work.

\paragraph{When to trust the judge.}
Retained judging does not make the judge a reliable verifier.
Even the best judge scores some wrong programs above correct ones, the smallest model is close to chance in the rarest languages, and one judge, Qwen2.5-Coder, accepts more wrong programs in rarer languages (Appendix~\ref{app:checks}).
The judge's score is most useful for ranking candidates and less useful as a final yes/no verdict.
It should support compilers, tests and human review, not replace them.

\section{Conclusion}

Across six models, 18 languages and two benchmarks, the ability to tell correct from incorrect code declines much less than the ability to write correct code as public code becomes scarce.

The gap holds when we compare programs of the same problem and when every judge scores the same programs, and judges catch the same simple bugs almost as well in rare languages as in Python. It is concentrated in the rarest languages and shrinks as models grow, but it remains reliable in five of six models. In rare languages, writing fails mostly because the code does not run. Along the way, we found and documented translation errors in MultiPL-E, the benchmark we build on.

 For people who work in low-resource languages, the model itself can help pick correct code without new training data: after a compiler check, a model's own judgment adds 2 to 13 points of accuracy, and the judgment of a stronger model adds up to 16.

\section*{Limitations}

We measure links between public code and model skill, not causes.
Public file counts are only an estimate of training data, and several of the rarest languages are also functional languages.
We judge only programs that run, and within-problem AUROC uses only problems with both a passing and a failing program, which leaves few problems in rare languages for small models; our fixed-writer and matched-bug tests address this, although the matched bugs are easy. We repaired the benchmark errors we found, but others may remain.
The model writes code in a completion format and judges code in a chat format.
Even in chat format with the correct Python solution given, many rare-language programs still fail to run (Section~\ref{sec:refsol}).
The probes read the hidden state while the model is asked to judge.
Testing them with a neutral prompt is a useful next step.
We use public benchmarks of short functions and models up to 27B parameters, mostly from one family.
New problems, longer programs and larger models would extend these results.

\bibliography{refs}

\appendix

\section{Implementation Details}
\label{app:impl}

\paragraph{Models.} We use the Hugging Face checkpoints \texttt{Qwen/Qwen3.5-\{2B,4B,9B,27B\}}, \texttt{ibm-granite/granite-4.1-8b} and \texttt{Qwen/Qwen2.5-Coder-7B-Instruct}. All runs used single NVIDIA RTX PRO 6000 or A100 GPUs. Measured as batched throughput on one RTX PRO 6000 (model loading excluded), judging a program takes 0.37, 0.38, 0.49, 0.49, 0.50 and 0.45 times the GPU time of writing one for Qwen3.5-2B, 4B, 9B, 27B, Granite and Qwen2.5-Coder.
This ratio $r$ sets the matched budget of Section~\ref{sec:use}.

\paragraph{Writing.} Generation stops at MultiPL-E's stop sequences, with two corrections applied to all models: for JavaScript, TypeScript, R, Perl, Julia, D, Go and Ruby we stop after the line that closes the function (a blank line can fall inside a function body), and for Python we restore the \texttt{print} stop sequence of the original HumanEval. The 512-token limit truncates at most 3.5\% of samples in any language for Qwen3.5-9B, 27B, Granite and Qwen2.5-Coder, but up to 8.5\% for Qwen3.5-4B and 15\% for Qwen3.5-2B, in OCaml and Haskell.

\paragraph{Judging score.} $p_\text{yes}$ sums the probabilities of the first tokens of ``yes'', ``Yes'' and ``YES'' at the first answer position, and likewise for $p_\text{no}$.
The probability mass on these tokens averages at least 0.98 for every model. Identical programs for the same problem are judged once.

\paragraph{Metrics.} Within-problem AUROC is pair-weighted, so problems with many programs count more.
Averaging per-problem AUROCs gives the same conclusions (Appendix~\ref{app:within}). Problems without both a passing and a wrong-answer program do not contribute (for Qwen3.5-2B, only 3 OCaml problems have both). Retained skill above 1 means a language scores above Python. Intervals come from a paired bootstrap over problems with 1,000 draws: each draw resamples one set of problems and applies it to every language.
A draw in which a rare language has no usable pair leaves that language out (only for Qwen3.5-2B, 4\% of draws). We report differences of slopes rather than ratios, because the judging slope is close to zero and a ratio would be unstable.

\paragraph{Robustness.} Dropping any one of the rarest three languages, or using the rarest five instead, leaves the rarest-three gap positive for the five models other than Qwen3.5-2B. File counts for the rarest three are missing from the published table of The Stack v2, so we estimate them from per-language file sizes (accurate to about $\pm$15\%).

\section{Full Main Results}
\label{app:full}

Table~\ref{tab:rq1full} gives the full main results.

\begin{table*}[!htbp]
  \centering
  \resizebox{\textwidth}{!}{%
  \begin{tabular}{lccccccccc}
\toprule
 & \multicolumn{6}{c}{HumanEval (151 problems)} & \multicolumn{3}{c}{MBPP (272 problems)} \\
\cmidrule(lr){2-7}\cmidrule(lr){8-10}
 & \multicolumn{2}{c}{\rhos{} with data size} & slope difference & \multicolumn{3}{c}{gap (judging $-$ writing)} & \multicolumn{3}{c}{gap (judging $-$ writing)} \\
\cmidrule(lr){2-3}\cmidrule(lr){5-7}\cmidrule(lr){8-10}
Model & writing & judging & per 10$\times$ data & 17 languages & rarest 3 & rarest 3, common ref. & 17 languages & rarest 3 & rarest 3, common ref. \\
\midrule
Qwen3.5-2B & 0.86$^*$ & $-$0.17 & 0.13 [$-$0.01, 0.26] & 0.44 [0.24, 0.65] & 0.31 [$-$0.19, 0.80] & 0.31 [$-$0.25, 0.88] & 0.48 [0.31, 0.68] & 0.95 [0.55, 1.33] & 0.93 [0.54, 1.29] \\
Qwen3.5-4B & 0.80$^*$ & 0.66$^*$ & 0.16 [0.09, 0.23] & 0.44 [0.32, 0.60] & 0.70 [0.45, 0.97] & 0.65 [0.43, 0.87] & 0.27 [0.17, 0.40] & 0.63 [0.48, 0.80] & 0.63 [0.49, 0.76] \\
Qwen3.5-9B & 0.83$^*$ & 0.48$^*$ & 0.19 [0.14, 0.23] & 0.25 [0.15, 0.35] & 0.50 [0.35, 0.66] & 0.55 [0.39, 0.72] & 0.17 [0.08, 0.29] & 0.45 [0.32, 0.59] & 0.53 [0.39, 0.67] \\
Qwen3.5-27B & 0.56$^*$ & 0.31 & 0.06 [0.02, 0.11] & 0.11 [0.01, 0.28] & 0.31 [0.16, 0.53] & 0.28 [0.15, 0.43] & $-$0.06 [$-$0.13, 0.00] & 0.10 [0.01, 0.20] & 0.22 [0.10, 0.34] \\
Granite-4.1-8B & 0.82$^*$ & 0.08 & 0.20 [0.13, 0.27] & $-$0.14 [$-$0.26, 0.01] & 0.27 [0.09, 0.49] & 0.67 [0.36, 1.13] & 0.11 [$-$0.07, 0.42] & 0.44 [0.19, 0.86] & 0.64 [0.36, 1.06] \\
Qwen2.5-Coder-7B & 0.75$^*$ & 0.11 & 0.15 [0.09, 0.23] & $-$0.02 [$-$0.16, 0.15] & 0.32 [0.11, 0.56] & 0.61 [0.33, 0.92] & 0.03 [$-$0.09, 0.21] & 0.20 [0.02, 0.41] & 0.44 [0.19, 0.74] \\
\bottomrule
\end{tabular}
}
  \caption{Writing versus judging as languages get rarer (judging: within-problem AUROC). \rhos: Spearman correlation of pass@1 and of AUROC with the log number of public files over 18 languages ($^*$: $p<0.05$). Slope difference: how much faster retained writing rises than retained judging per tenfold increase in public code. Gap: retained judging minus retained writing, averaged over the 17 non-Python languages or over the rarest three, relative to Python or to the common-language reference (for MBPP this reference excludes Python, whose prompts we rebuilt; Appendix~\ref{app:mbpp}). Brackets: 95\% bootstrap intervals.}
  \label{tab:rq1full}
\end{table*}

\begin{table}[tb]
  \centering\small
  \resizebox{\columnwidth}{!}{%
  \begin{tabular}{llcccc}
\toprule
Model & Languages & Scratch & Py comment & Pseudocode & Chat instr. \\
\midrule
Qwen3.5-9B & Common 4 & 0.59 / 0.12 & 0.74 / 0.11 & 0.79 / 0.09 & 0.84 / 0.09 \\
 & Rarest 3 & 0.17 / 0.64 & 0.24 / 0.67 & 0.27 / 0.63 & 0.35 / 0.57 \\
\midrule
Qwen2.5-Coder-7B & Common 4 & 0.77 / 0.08 & 0.81 / 0.08 & 0.85 / 0.08 & 0.82 / 0.10 \\
 & Rarest 3 & 0.31 / 0.52 & 0.35 / 0.55 & 0.39 / 0.51 & 0.38 / 0.52 \\
\midrule
Qwen3.5-27B & Common 4 & 0.69 / 0.09 & 0.67 / 0.12 & 0.85 / 0.06 & 0.95 / 0.03 \\
 & Rarest 3 & 0.45 / 0.40 & 0.50 / 0.42 & 0.54 / 0.39 & 0.60 / 0.36 \\
\bottomrule
\end{tabular}
}
  \caption{Translation formats: pass rate/share of samples that fail to compile, crash or time out, averaged over four common languages (Java, C++, JavaScript, TypeScript) and the rarest three (OCaml, D, Racket). \emph{Scratch}: main run (pass rate on the same problems). Empty answers count as failures.}
  \label{tab:transprompt}
\end{table}

\section{Data and Test Repairs}
\label{app:data}

We use MultiPL-E at a fixed revision (the latest Hugging Face release, of July 2025), and the Python problems come from the original HumanEval.
Some problems cannot be solved by any program, because their prompt or tests do not compile.
We found them in two steps: a hand-written correct solution failed, and then we ran the error-raising function of Section~\ref{sec:setup} on every test file, which must compile and then fail when it runs.
We repaired 30 such test files and kept the task and the test values of the original Python tests (Table~\ref{tab:bugs}).
On each original file, a correct solution fails with the listed error; after repair, the error-raising function fails when it runs and a correct solution passes.
All 30 bugs are still produced by MultiPL-E's current translators.
In 25 Julia prompts, the doc comment closes too early and the file cannot parse whatever the model writes, so we move the closing quotes to their own line; we reported this bug, and it is now fixed in the translator.
One C++ problem cannot compile and is excluded, and six OCaml translations are missing from the dataset.
We also apply MultiPL-E's later translator fixes for OCaml negative numbers and contradictory tests, which are not yet in the released data.

\begin{table}[t]
  \centering
  \small
  \setlength{\tabcolsep}{3pt}
  \begin{tabular}{@{}lll@{}}
    \toprule
    Lang. & Problems & Bug \\
    \midrule
    OCaml & 12, 90, 128, 162 & \texttt{None} as \texttt{Some(None)} \\
    OCaml & 84, 91, 153 & capitalized name \\
    OCaml & 95, 111 & dict type \texttt{(k, v) list} \\
    OCaml & 151 & \texttt{[]} as \texttt{[.0]} \\
    OCaml & 68, 142 & quote in doc comment \\
    OCaml & 87 & tuple-list type \\
    Haskell & 12, 90, 128, 136, 162 & \texttt{None} as \texttt{Just (Nothing)} \\
    Haskell & 84, 91 & capitalized name \\
    Haskell & 151 & \texttt{[]} as \texttt{[.0]} \\
    Haskell & 51 & raw newline in a string \\
    Haskell & 120, 152 & name clashes with Prelude \\
    Haskell & 71, 92 & float \texttt{(-1).0} \\
    JavaScript & 51 & raw newline in a string \\
    Go & 87 & wrong slice types \\
    Julia & 95 & stray \texttt{>} in dict type \\
    PHP & 23 & \texttt{strlen} redefined \\
    \bottomrule
  \end{tabular}
  \caption{Bugs in MultiPL-E HumanEval that make problems unsolvable (numbers are HumanEval problem IDs). All are still produced by MultiPL-E's current translators.}
  \label{tab:bugs}
\end{table}

\section{MBPP Replication}
\label{app:mbpp}

MultiPL-E has no Python version of MBPP, so we build the Python prompts from the typed Python source files that the other languages were translated from.
The test check of Section~\ref{sec:setup} found 280 broken test files, so we drop the affected problems, which leaves 272.
Our first Python prompts copied the source files verbatim, and Qwen3.5-9B and 27B continued them with the files' next lines (a marker comment and an empty body) in 78\% and 93\% of samples.
With the HumanEval layout instead, empty bodies fall to 0--8\% and Python pass@1 rises to 0.40--0.72.
This suggests the models saw the benchmark's source files during training.
Because only Python was re-run, we also report MBPP relative to a common-language reference without Python (Java, JavaScript, PHP, C++), which the Python prompt cannot affect.
Both references give a positive rarest-three gap for all six models (Table~\ref{tab:rq1full}).

\section{Prompts}
\label{app:prompts}

\texttt{\{name\}} is the language name and \texttt{\{code\}} is the problem's signature and doc comment followed by the program.
Each prompt is wrapped in the model's chat template, with thinking disabled except where the model reasons before answering.

\begin{small}
\begin{verbatim}
Main:
Below is a {name} function. Its comment
describes what it must do.
```{code}```
This function will be checked with hidden
unit tests. Will it compile, run without
errors, and pass all the tests? Answer
with only one word: yes or no.

\end{verbatim}
\end{small}

Two variants test the wording: a \emph{reworded} prompt asks whether the code is a correct solution for every valid input, and an \emph{inverted} prompt asks whether the function contains a bug (scored as $1-\pyes$).

In the reference-solution experiment (Section~\ref{sec:refsol}), the model's own first passing Python solution is given in one of three formats, with five samples per problem.
\emph{Python comment:} the solution in a comment above the standard prompt.
\emph{Pseudocode:} the model first rewrites the solution as numbered, language-neutral steps, which replace the Python code in the comment.
\emph{Explicit request:} in the chat template, the model is told that the Python code is correct, asked to translate it while keeping the given prompt lines, and shown the standard prompt in a code block.
We keep the text after the signature line of its answer and apply the usual stop rules, so the result is scored like a completion.
At most 4\% of answers in any language lack a usable code block or signature line, and they count as failures. Table~\ref{tab:transprompt} compares the three formats.

\section{Within-Problem AUROC and Reranking}
\label{app:within}

Table~\ref{tab:within} compares pooled AUROC, within-problem AUROC and a problem-only score that gives every program the judge's mean $\pyes$ on its problem.
The problem-only score comes close to the pooled AUROC.
A problem-only \emph{judge}, which sees only the signature and doc comment, reaches a pooled AUROC of 0.57--0.78 in Python and 0.54--0.66 in the rarest three on HumanEval, while its within-problem AUROC is 0.5 by construction.
Averaging per-problem AUROCs instead of pooling pairs gives rarest-three gaps of 0.69, 0.56, 0.25, 0.21 and 0.30 for Qwen3.5-4B, 9B, 27B, Granite and Qwen2.5-Coder (pair-weighted: 0.70, 0.50, 0.31, 0.27, 0.32), all with intervals above zero.
The compiler check uses the compile-error outcome, an error raised before any code runs (syntax, type or unbound-name errors).
We read it from the test run, and it does not remove runtime errors.

\begin{table}[tb]
  \centering\small
  \setlength{\tabcolsep}{3pt}
  \resizebox{\columnwidth}{!}{%
  \begin{tabular}{lcccccc}
\toprule
 & \multicolumn{3}{c}{Python} & \multicolumn{3}{c}{Rarest 3} \\
\cmidrule(lr){2-4}\cmidrule(lr){5-7}
Model & pooled & within & problem only & pooled & within & problem only \\
\midrule
Qwen3.5-2B & 0.87 & 0.80 & 0.84 & 0.80 & 0.62 & 0.80 \\
Qwen3.5-4B & 0.88 & 0.83 & 0.81 & 0.85 & 0.78 & 0.81 \\
Qwen3.5-9B & 0.92 & 0.88 & 0.83 & 0.83 & 0.79 & 0.78 \\
Qwen3.5-27B & 0.94 & 0.89 & 0.86 & 0.87 & 0.83 & 0.82 \\
Granite-4.1-8B & 0.89 & 0.86 & 0.84 & 0.80 & 0.72 & 0.77 \\
Qwen2.5-Coder-7B & 0.85 & 0.82 & 0.78 & 0.73 & 0.73 & 0.67 \\
\bottomrule
\end{tabular}
}
  \caption{Pooled AUROC, within-problem AUROC and a problem-only score (self-judging, HumanEval; rarest 3 = mean over OCaml, D and Racket).}
  \label{tab:within}
\end{table}

\begin{table*}[!htbp]
  \centering\small
  \resizebox{\textwidth}{!}{%
  \begin{tabular}{llcccccccc}
  \toprule
   & & \multicolumn{2}{c}{Python} & \multicolumn{5}{c}{Rarest 3 (OCaml, D, Racket)} & share of oracle \\
  \cmidrule(lr){3-4}\cmidrule(lr){5-9}
  Writer & Judge & pass@1 & pick & pass@1 & compiles & pick & compiles $+$ pick & oracle & gain (18 langs) \\
  \midrule
  Qwen3.5-2B & self & 0.31 & 0.47 & 0.03 & 0.06 & 0.06 & 0.09 & 0.11 & 0.37 \\
   & Qwen3.5-27B & & 0.62 & & & 0.08 & 0.10 & & 0.77 \\
  Qwen3.5-4B & self & 0.57 & 0.81 & 0.09 & 0.17 & 0.17 & 0.24 & 0.31 & 0.53 \\
   & Qwen3.5-27B & & 0.88 & & & 0.23 & 0.29 & & 0.76 \\
  Qwen3.5-9B & self & 0.61 & 0.81 & 0.16 & 0.27 & 0.31 & 0.38 & 0.48 & 0.57 \\
   & Qwen3.5-27B & & 0.83 & & & 0.38 & 0.42 & & 0.75 \\
  Qwen3.5-27B & self & 0.79 & 0.91 & 0.44 & 0.59 & 0.60 & 0.72 & 0.79 & 0.62 \\
  Granite-4.1-8B & self & 0.73 & 0.89 & 0.24 & 0.37 & 0.33 & 0.42 & 0.51 & 0.41 \\
   & Qwen3.5-27B & & 0.90 & & & 0.40 & 0.48 & & 0.69 \\
  Qwen2.5-Coder-7B & self & 0.76 & 0.85 & 0.29 & 0.41 & 0.39 & 0.49 & 0.62 & 0.41 \\
   & Qwen3.5-27B & & 0.93 & & & 0.48 & 0.57 & & 0.69 \\
  \bottomrule
  \end{tabular}}
  \caption{Choosing one of ten samples. \emph{pass@1}: a random sample. \emph{Pick}: the sample with the highest $\pyes$. \emph{Compiles}: discard samples that fail to compile, then choose at random (needs a compiler but no tests; counts as a failure if nothing compiles). \emph{Compiles $+$ pick}: discard, then take the judge's pick. \emph{Oracle}: the upper limit, where at least one of the ten passes. \emph{Share of oracle gain (18 languages)}: (pick $-$ pass@1) / (oracle $-$ pass@1), averaged over all 18 languages, not only the rarest three. Confidence intervals and the matched-budget comparison are in Table~\ref{tab:rerankci}.}
  \label{tab:rerank}
\end{table*}

\begin{table}[tb]
  \centering\small
  \setlength{\tabcolsep}{3pt}
  \resizebox{\columnwidth}{!}{%
  \begin{tabular}{llccc}
\toprule
Writer & Judge & compiles $+$ pick $-$ compiles & matched budget: gain & mean $k$ \\
\midrule
Qwen3.5-2B & self & 0.023 [0.010, 0.037] & 0.016 [0.003, 0.031] & 9.1 \\
Qwen3.5-2B & Qwen3.5-27B & 0.041 [0.024, 0.058] & -- & -- \\
Qwen3.5-4B & self & 0.072 [0.048, 0.097] & 0.059 [0.037, 0.081] & 8.7 \\
Qwen3.5-4B & Qwen3.5-27B & 0.121 [0.094, 0.149] & -- & -- \\
Qwen3.5-9B & self & 0.110 [0.084, 0.138] & 0.088 [0.059, 0.117] & 8.0 \\
Qwen3.5-9B & Qwen3.5-27B & 0.156 [0.122, 0.191] & -- & -- \\
Qwen3.5-27B & self & 0.133 [0.106, 0.159] & 0.115 [0.087, 0.143] & 7.3 \\
Granite-4.1-8B & self & 0.054 [0.030, 0.078] & 0.016 [$-$0.007, 0.039] & 8.1 \\
Granite-4.1-8B & Qwen3.5-27B & 0.109 [0.084, 0.137] & -- & -- \\
Qwen2.5-Coder-7B & self & 0.089 [0.060, 0.117] & 0.071 [0.042, 0.099] & 7.7 \\
Qwen2.5-Coder-7B & Qwen3.5-27B & 0.164 [0.137, 0.192] & -- & -- \\
\bottomrule
\end{tabular}
}
  \caption{Rarest three, HumanEval. Gain of the judge's pick over a random pick after the compiler check, with the 95\% range from resampling problems. Matched budget (self-judging only): the budget equals the cost of writing ten samples; samples are drawn one at a time, each costs 1, each sample that compiles costs $r$ more to judge (Appendix~\ref{app:impl}), and sampling stops before the budget would be exceeded. The baseline is the compiler check with a random pick over all ten.}
  \label{tab:rerankci}
\end{table}

\section{Matched Bugs Across Languages}
\label{app:matched}

\emph{Seed:} for each problem we take HumanEval's correct Python solution and make buggy versions with one changed operator (comparison flips, $\pm1$ constants, \texttt{==}/\texttt{!=}, boolean, arithmetic and min/max swaps).
We keep 338 buggy versions from 134 problems that run but fail a test.
\emph{Translate:} Qwen3.5-27B translates the correct solution into Java, Lua, OCaml, D and Racket.
The first translation that passes all tests is the correct program (570 of 755 language--problem pairs).
\emph{Carry:} the 27B sees the correct Python program, its buggy version and the correct translation, and makes the same one-place change.
We keep an answer only if it differs from the correct program by one contiguous edit of at most 12 characters inside the function body and fails a test.
This gives 208, 260, 165, 156 and 149 pairs in Java, Lua, OCaml, D and Racket, and 46 pairs from 31 problems exist in all six languages.
Paired accuracy is the share of pairs in which the correct program gets the higher $\pyes$ (ties count one half), and retained judging is $(\text{acc}_L - 0.5)/(\text{acc}_{\text{Py}} - 0.5)$.
Because the 27B wrote all matched programs and is also a judge, we checked the other five judges separately; they give the same picture (0.89--1.03).

\section{Further Checks}
\label{app:checks}

\paragraph{Self-preference.}
Every model judged every other model's programs. We predict each writer--judge score from the average strength of its writer and of its judge (an additive model) and compare each self-judging score with its prediction.
The difference is $-0.002$ on average over the 17 non-Python languages and $-0.014$ in the rarest three.

\paragraph{Question wording.}
A reworded question changes within-problem AUROC by about 0.03 or less. An inverted question (``Does this function contain a bug?'', scored as $1 - \pyes$) is harder, especially for small models (Qwen3.5-2B: Python 0.80 $\to$ 0.63), but the rarest-three gap stays positive and reliable for the five models other than Qwen3.5-2B under every wording.

\paragraph{Reasoning before answering.}
Qwen3.5-9B and 27B reason for up to 8,192 tokens on about 3,500 programs each.
If the budget is reached (18\% and 12\% of programs), we close the reasoning and read the answer. Reasoning raises the 9B model's within-problem AUROC from 0.84 to 0.93 in Python and from 0.78 to 0.96 in the rarest three, and its rarest-three gap from 0.55 to 0.80. For the 27B model the gains are smaller (0.93 $\to$ 0.98 and 0.85 $\to$ 0.90), and its gap stays at 0.27--0.29.

\paragraph{Controlled edits.}
Section~\ref{sec:edits} summarizes these tests. Over all 36 writer--judge pairs, the original scores above its own buggy version 94\% of the time in Python and 83--92\% in the rarest three, so bug detection weakens slightly in rare languages.
The 27B judge stays at 0.95--0.99 everywhere.

\paragraph{Leniency.}
The share of programs judged correct ($\pyes \ge 0.5$) minus the true pass rate grows in rarer languages only for Qwen2.5-Coder ($+0.18$ in Python, $+0.36$ in the rarest three).
AUROC is not affected by such shifts.

\paragraph{Writing failures.}
\label{app:why}

For Qwen3.5-9B, the shares of all samples that are compile errors, runtime errors and timeouts are 0.01, 0.06 and 0.00 in Python; 0.53, 0.03 and 0.01 in OCaml; 0.68, 0.02 and 0.00 in D; and 0.42, 0.17 and 0.03 in Racket. The other models show the same pattern.
In the reference-solution experiment, the Python-comment format interferes with writing: Qwen3.5-9B and Qwen2.5-Coder copy Python syntax into Ruby (Qwen3.5-9B 0.48 $\to$ 0.13), and the 27B often leaves C++ and Java bodies empty.
Neither happens with pseudocode or the explicit request.

\section{Linear Probes}
\label{app:probes}
\begin{table}[tb]
  \centering\small
  \setlength{\tabcolsep}{4pt}
  \resizebox{\columnwidth}{!}{%
  \begin{tabular}{lcccc}
\toprule
 & \multicolumn{4}{c}{training programs ($N=400$) from} \\
\cmidrule(lr){2-5}
Model & same lang. & Python & one other & mix of 17 \\
\midrule
Qwen3.5-2B & 0.60 & 0.80 & 0.47 & 0.55 \\
Qwen3.5-4B & 0.62 & 0.72 & 0.78 & 0.76 \\
Qwen3.5-9B & 0.69 & 0.76 & 0.75 & 0.74 \\
Qwen3.5-27B & 0.79 & 0.78 & 0.83 & 0.83 \\
Granite-4.1-8B & 0.62 & 0.55 & 0.61 & 0.61 \\
Qwen2.5-Coder-7B & 0.57 & 0.58 & 0.68 & 0.60 \\
\bottomrule
\end{tabular}
}
  \caption{Probes trained on the same amount of data (400 programs from the training folds), tested on the rarest three (within-problem AUROC). \emph{One other}: the average of three probes, each trained on one randomly chosen other language. The probe trained on all 17 other languages is in Table~\ref{tab:probe}.}
  \label{tab:probefull}
\end{table}

Linear probes \citep{alain2016probes} read information from a model's hidden states, and such signals predict code correctness in Python, C++ and Java \citep{he2026codecircuit}.
We feed each model the judging prompt for up to 300 passing and 300 wrong-answer programs per language and save the hidden state at the last prompt token, where the answer is read.
Probes are standardized logistic regressions ($C=0.01$) on PCA-reduced states ($\min(256, n-1)$ components), with 5-fold cross-validation split by problem.
For the cross-language probe, the test language is excluded from every step: PCA, standardization, layer choice and training.
Table~\ref{tab:probefull} fixes the training size at 400 programs (the smallest same-language set has about 480).
A probe trained on the test language itself is weaker (0.57--0.79), and no other source is consistently best.
Training on all 17 others (Table~\ref{tab:probe}) works about as well or better for most models, so the amount of data matters more than diversity. As baselines, the same classifier uses either length features (characters, lines and tokens) or TF-IDF features of character 3--5-grams.

\end{document}